\documentclass{article}

\PassOptionsToPackage{numbers,square,sort}{natbib}
\PassOptionsToPackage{table}{xcolor}
\usepackage[preprint,purple]{ail_at_hku}
\usepackage{amsmath,amsfonts}
\usepackage{booktabs,multirow,tabularx}
\newcolumntype{Y}{>{\centering\arraybackslash}X}
\usepackage{graphicx}
\usepackage{hyperref}

\newcommand{\method}{Atom-0.5}
\newcommand{\titlemethod}{\raisebox{-0.12em}{\includegraphics[height=1.05em]{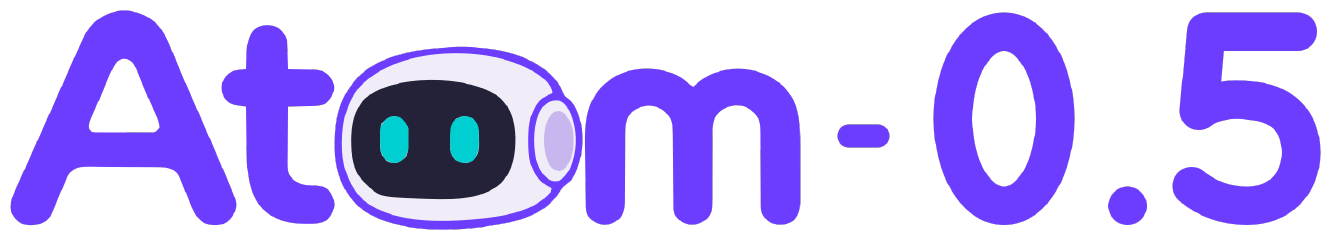}}}
\title{\titlemethod: Continual Pretraining of World Action Models\\from Human Egocentric and Robot Data}
\hypersetup{pdftitle={Atom-0.5: Continual Pretraining of World Action Models from Human Egocentric and Robot Data}}

\newcommand{\projectwebsite}{}
\newcommand{\modelweights}{}
\newcommand{\projectcode}{}
\author{%
  \begin{minipage}{\linewidth}
    \centering
    \small\ailheadingfont
    Xiaoquan Sun\textsuperscript{1, 3, $\dagger$}
    \quad
    Dongchen Zheng\textsuperscript{1, 2}
    \quad
    Junyang Zheng\textsuperscript{2}
    \quad
    Xinyu Tong\textsuperscript{2}
    \quad
    Can Chen\textsuperscript{2}
    \quad
    Jiayu Chen\textsuperscript{1, 2, $\ddagger$}
    \\[6pt]
    \small\normalfont\rmfamily
    \mbox{%
    \textsuperscript{1}The University of Hong Kong
    \quad
    \textsuperscript{2}INFIFORCE
    \quad
    \textsuperscript{3}Huazhong University of Science and Technology}
    \\[6pt]
    \small\normalfont\rmfamily
    \textsuperscript{$\dagger$}Project leader
    \quad
    \textsuperscript{$\ddagger$}Corresponding author
  \end{minipage}%
}

\begin{document}
\raggedbottom
\maketitle
\enlargethispage{\baselineskip}
\begin{abstract}{\projectwebsite}{\modelweights}{\projectcode}
World action models jointly learn visual dynamics and
robot actions, providing a foundation for robotic manipulation.
As human and robot datasets expand, incorporating new
interaction experience requires addressing differences
in data quality and supervision.
We present \textbf{\method}, a world action model developed
through two stages of continual pretraining on human and
robot data.
Our Atom-Cur pipeline screens visual quality, motion
consistency across modalities, and video and instruction
alignment.
The two stages use approximately 6,100 hours of data in
total from 14 datasets spanning human egocentric videos,
real robot data, and simulation data, with historical
data accounting for 15\% of the duration in each stage.
Video and action experts interact through joint attention
and learn visual dynamics and continuous control using
flow matching.
For tasks where current observations do not reveal completed
interactions, we introduce a Memory Module that stores
subtask descriptions paired with key observations,
allowing the planner to predict the current subtask
using interaction history.
An auxiliary Progress Head estimates normalized
demonstration progress and provides progress supervision
to the history representation shared with the action branch.
Temporal rewind augmentation assigns decreasing progress
targets to reversed segments to reduce reliance on
sequence position for progress prediction.
Evaluations on four simulation benchmarks and real
robotic platforms demonstrate strong performance across
diverse manipulation tasks.
\end{abstract}

\noindent
  \begin{minipage}{\textwidth}
    \captionsetup{type=figure}
    \centering
    \includegraphics[width=1\linewidth,height=.35\textheight,keepaspectratio]{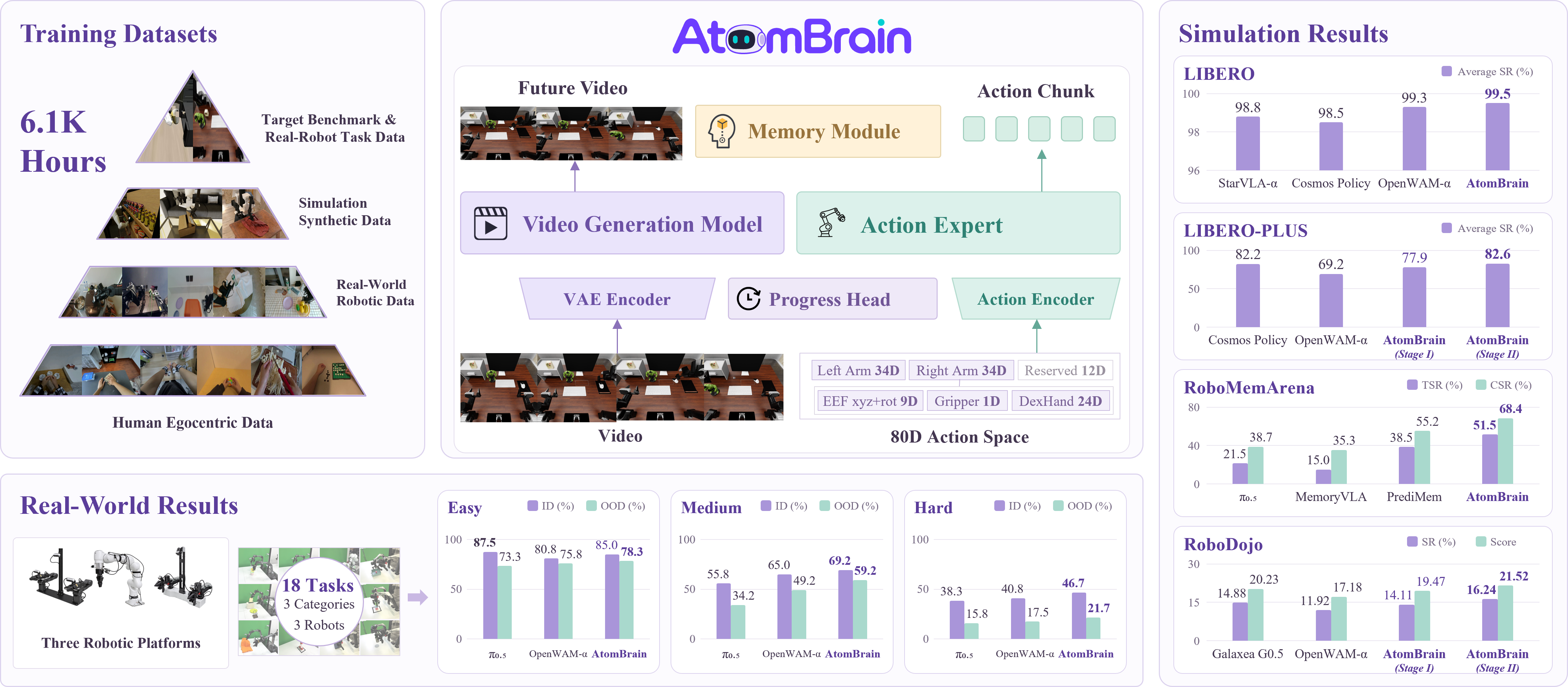}
    \caption{\textbf{Overview of \method{}.}
      Continual pretraining on heterogeneous human and robot data
      supports joint video--action modeling with memory and progress
      estimation. We evaluate \method{} on four simulation benchmarks
      and 18 real-world tasks.}
    \label{fig:teaser}
  \end{minipage}
\par\medskip

\section{Introduction}
\label{sec:intro}
World-Action Models (WAMs) provide a unified framework for
robotic manipulation by jointly modeling visual dynamics and
action generation~\cite{atomego,dreamzero,motus,last10}.
Recent work has transferred spatiotemporal priors from
pretrained video models to robot control, advancing the
integration of visual prediction and action
learning~\cite{kim2026cosmos,vpp2}.
Meanwhile, aligning heterogeneous manipulation data has
enabled large-scale embodied pretraining~\cite{ego2robot}.
As interaction data continue to grow, models must acquire
new skills while retaining previously learned capabilities,
a challenge studied in continual robot
learning~\cite{liu2026vla_continual,clark2026multisensory}.
This raises a central question:

\textbf{\textit{How can a pretrained WAM continually
incorporate new interaction experience while retaining
existing skills and improving downstream manipulation
performance and generalization?}}

Addressing this question requires handling data quality issues
and shifts in the training distribution.
Estimated hand poses in human egocentric data may be noisy,
while robot data may contain poor-quality videos, trajectory
anomalies, and cross-modal inconsistencies.
Continual pretraining must therefore filter unreliable data
and balance new interaction experience with historical data
to mitigate forgetting.
Long-horizon manipulation also requires interaction history.
Current observations may not reveal occluded objects,
completed subtasks, or previous interactions, potentially
leading to repeated actions or skipped steps.
The model must retain decision-relevant history and estimate
task progress to support subsequent planning and action
generation.

In this paper, we present \textbf{\method}, a WAM continually pretrained from human egocentric and robot data. \method{} incorporates new interaction data through successive pretraining stages with historical replay. It further combines event-based planning and a progress head to support manipulation requiring
temporal context.
Our main contributions are summarized as follows:

\begingroup
\settowidth{\leftmargini}{\labelitemi}
\addtolength{\leftmargini}{\labelsep}
\begin{itemize}
    \item We develop Atom-Cur and a two-stage continual
    pretraining pipeline for heterogeneous human and robot
    data, combining multimodal data curation with historical
    replay comprising 15\% of the data duration at each stage.

    \item We introduce a memory module that associates
    subtask descriptions with key observations to guide
    planning from interaction history, alongside a
    progress head for task progress estimation.
    Temporal rewind augmentation introduces backward
    transitions to discourage reliance on monotonic
    temporal order.

    \item We evaluate \method{} in simulation and the real world.
    On LIBERO-PLUS, \method{} achieves 82.6\% \textbf{SR},
    compared with 69.2\% for OpenWAM-$\alpha$~\cite{openwam_alpha}
    and 73.6\% for $\pi_{0.5}$~\cite{pi05}.
    On real-world tasks under the OOD setting, \method{}
    achieves 53.1\% \textbf{SR}, compared with 47.5\%
    and 41.1\% for the two baselines, respectively.
\end{itemize}
\endgroup
\section{Related Work}
\label{sec:fMormatting}

\noindent\textbf{World-Action Models.}
Vision-Language-Action models map visual observations
and instructions to robot actions~\cite{llava-vla,atomvla,cot_vla,pdvla}.
Building on predictive modeling, WAMs
couple visual dynamics with action generation~\cite{gigaworld_policy,mm_act}.
Motus~\cite{motus} integrates understanding, video, and action
experts, while DreamZero~\cite{dreamzero} jointly predicts
future video and actions using a pretrained diffusion model.
OpenWAM~\cite{openwam_alpha} studies WAM architectures and
pretraining on human egocentric and robot data.

\noindent\textbf{Continual Learning.}
Continual learning enables robot policies to acquire new
skills while mitigating forgetting.
Recent studies investigate continual adaptation of pretrained
VLA policies and the effectiveness of experience
replay~\cite{liu2026vla_continual,continualvla}.
Multisensory continual learning further incorporates new
sensory modalities while replaying pretraining data to
preserve existing capabilities~\cite{clark2026multisensory}.
FAN~\cite{fan} addresses action representation drift by
maintaining fixed normalization statistics throughout
continual adaptation.

\noindent\textbf{Memory Modules.}
Memory modules retain decision-relevant history for
long-horizon manipulation.
MemoryVLA~\cite{memoryvla} maintains perceptual and cognitive
memory, while HiMem-WAM~\cite{himem-wam} writes compact task
states at predicted skill boundaries.
Mem-0~\cite{chen2026rmbench} employs explicit memory components
to support history-dependent manipulation.
ReWiND~\cite{zhang2025rewind} uses video rewinding to learn
language-conditioned progress estimates, providing dense
reward supervision for policy learning.


\section{Datasets}
\begin{figure}[!htbp]
    \centering
    \includegraphics[width=.80\linewidth,height=.28\textheight,keepaspectratio]{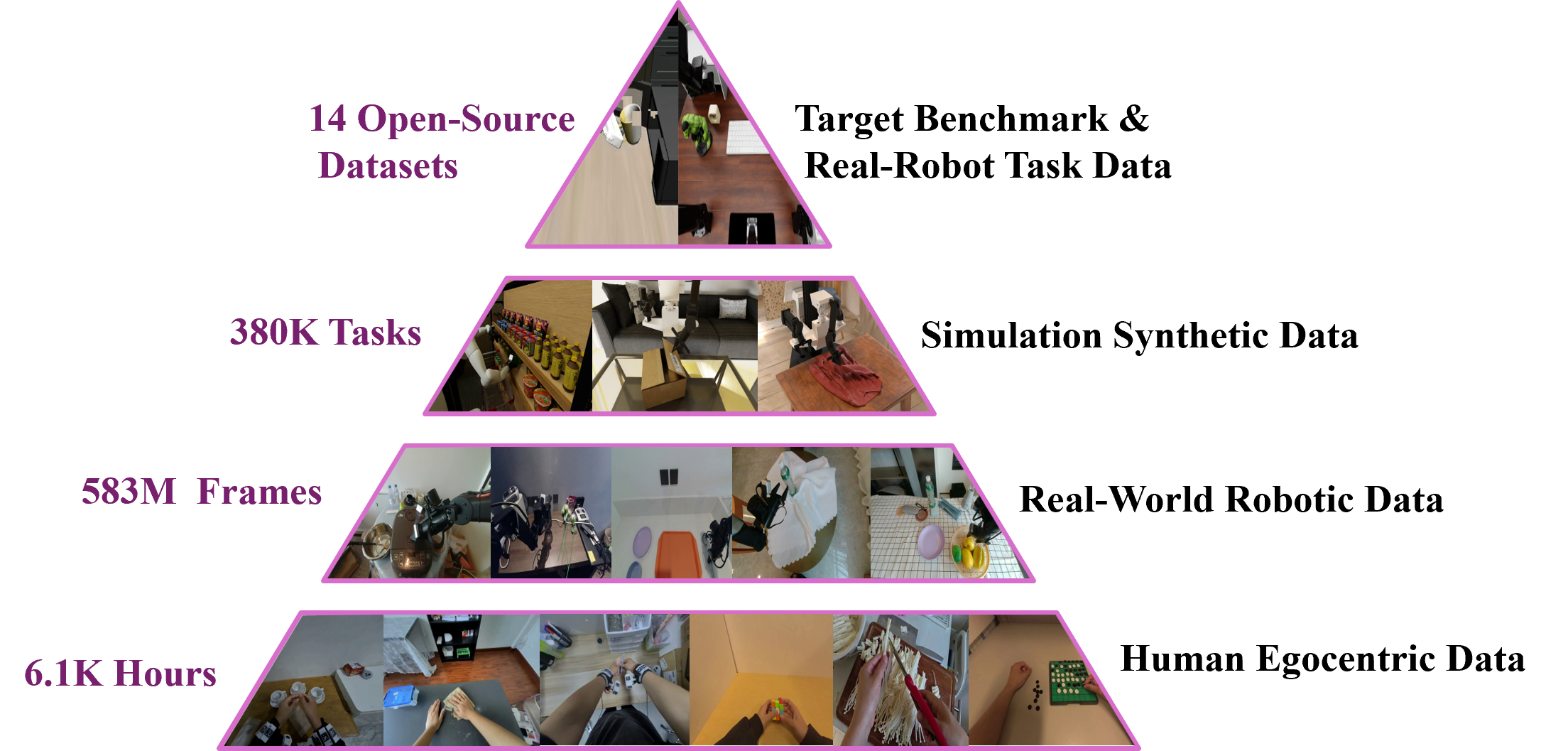}
    \caption{
   \textbf{\method~ Datasets}.
    Human egocentric data, real-world robotic data, and simulation synthetic
    data are used for pretraining, while target
    benchmark and real-robot task data are used for post-training.
}
    \label{fig:datasets}
\end{figure}
As shown in Figure.~\ref{fig:datasets}, our training data comprise
four categories: human egocentric data, real-world robot data,
simulation synthetic data, and target benchmark and real-robot
task data. The first three categories are used for pretraining and
collectively comprise approximately 6.1K hours, 583M frames, and
380K tasks. Target benchmark and real-robot task data are used for
post-training to adapt the model to specific tasks and robot platforms.

\noindent\textbf{Human egocentric data.}
We select human egocentric data from EgoPro and EgoStandard~\cite{lightwheel2026egosuite}, EgoDex~\cite{hoque2026egodex}, Open-AoE~\cite{li2026openaoe}, and Ego-Exo4D~\cite{grauman2024egoexo4d}.
From approximately 10.85K hours of available data comprising 1.106B frames, we curate 2.8K hours for pretraining, corresponding to an estimated 252M frames.
These data support video prediction to learn visual dynamics during human--object interactions, without action supervision.

\noindent\textbf{Real-world robot data.}
We select data from open-source real robot datasets, including DROID~\cite{khazatsky2024droid}, RealSource World~\cite{realsourceworld}, RoboMIND~\cite{wu2025robomind}, AgiBotWorld~\cite{agibotworld2026}, BC-Z~\cite{jang2022bcz}, RoboCOIN~\cite{wu2025robocoin}, ARIO~\cite{wang2024ario}, and the Galaxea Open-World Dataset~\cite{galaxea2025}. These sources cover diverse robot embodiments and manipulation tasks in real world.
We use joint space or end-effector action supervision according to the available annotations, while trajectories without valid action labels contribute only to video prediction.

\noindent\textbf{Simulation Synthetic data.}
We select simulation synthetic data from RoboMIND~\cite{wu2025robomind} and InternData-A1~\cite{interndata}.
These data span different robot embodiments, manipulation tasks, and interaction scenarios.
The simulated trajectories provide paired video and action supervision for jointly learning visual dynamics and robot control.

\noindent\textbf{Target benchmark and real-robot task data.}
We use target benchmark and real-robot data for post-training.
For each real-world task, we collect 200 demonstration
trajectories. For the LIBERO~\cite{libero}, RoboMemArena~\cite{robomemarena},
and RoboDojo~\cite{robodojo} benchmarks, we use their 
released datasets.

\section{Atom-Cur}
\begin{figure}[!htbp]
    \centering
    \includegraphics[width=\linewidth]{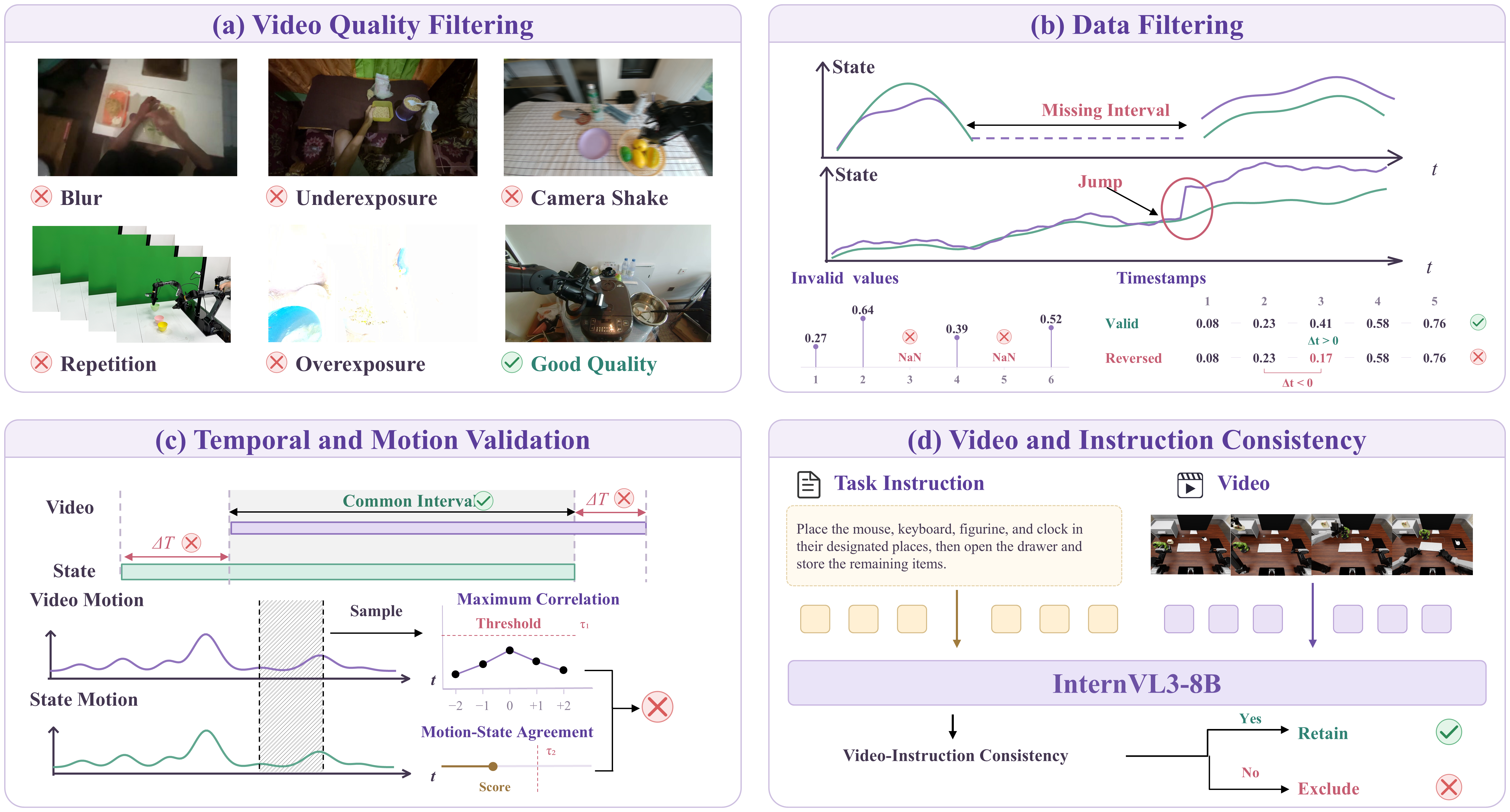}
    \caption{
        \textbf{Pipeline of Atom-Cur}.
        (a) Video quality filtering,
        (b) Data filtering,
        (c) Temporal and motion validation, and
        (d) Video and instruction consistency assessment.
    }
    \label{fig:atom_cur}
\end{figure}
We aggregate multiple open-source datasets, which may contain visual defects, trajectory anomalies, and misalignment among videos, motion signals, and task instructions. Drawing on the data curation practices of OpenWAM~\cite{openwam_alpha} and Ego2Robot~\cite{ego2robot}, we develop \textbf{Atom-Cur}, a pipeline for data cleaning. As shown in Figure.~\ref{fig:atom_cur}.

\noindent\textbf{Video quality filtering.}
We examine uniformly sampled frames for severe blur and exposure abnormalities, and analyze frame differences and camera motion to identify excessive repetition, prolonged static content, and pronounced camera shake. Clips that fail to meet the dataset's quality criteria are excluded from the candidate training set.

\noindent\textbf{Data filtering.}
We check hand and camera trajectories and robot state or action sequences for invalid values, missing segments, and timestamp irregularities, and assess motion anomalies using velocity and acceleration. Where applicable, we further detect trajectory jumps, abrupt rotations, and abnormal hand geometry. Data that fail to meet these requirements are excluded.

\noindent\textbf{Temporal and motion validation.}
We compare temporal coverage and duration across video, trajectory, and control streams. Video motion signals and changes in actions, states, or hand trajectories are resampled over a common time interval and normalized. A motion mismatch is flagged only when both the maximum correlation within a lag window of $\pm 2$ resampled time steps and motion state agreement fall below their respective thresholds.

\noindent\textbf{Video and instruction consistency.}
For remaining episodes, we invoke InternVL3-8B~\cite{internvl3-8b} when modality conflicts remain or only video checks have been applied. The model assesses viewpoint suitability and observable manipulation, and checks consistency between video content and task instructions when available. Episodes that fail to meet the quality requirements are excluded.

\section{\method}

\noindent\textbf{Model Architecture.}
Given multi-visual observations $\mathbf{o}_t$, proprioceptive state
$\mathbf{s}_t$, and the current language condition $c_t$, \method~jointly
models future visual dynamics and continuous robot actions. We adopt Wan2.2-TI2V-5B~\cite{wan2.2} as Video Generation Model~(VGM) backbone and couple
it with a dedicated action diffusion transformer.
The video and action branches maintain separate parameters
and exchange information through joint self-attention within
a Mixture-of-Transformers (MoT) architecture. We encode visual inputs into latent representations using a
frozen VAE encoder and obtain instruction embeddings from
a frozen text encoder.
Learned projections embed continuous actions and map the
proprioceptive state to an additional context token.
Both experts incorporate instruction and state context through
their respective cross-attention layers.

\begin{figure}[t]
    \centering
    \includegraphics[width=\linewidth]{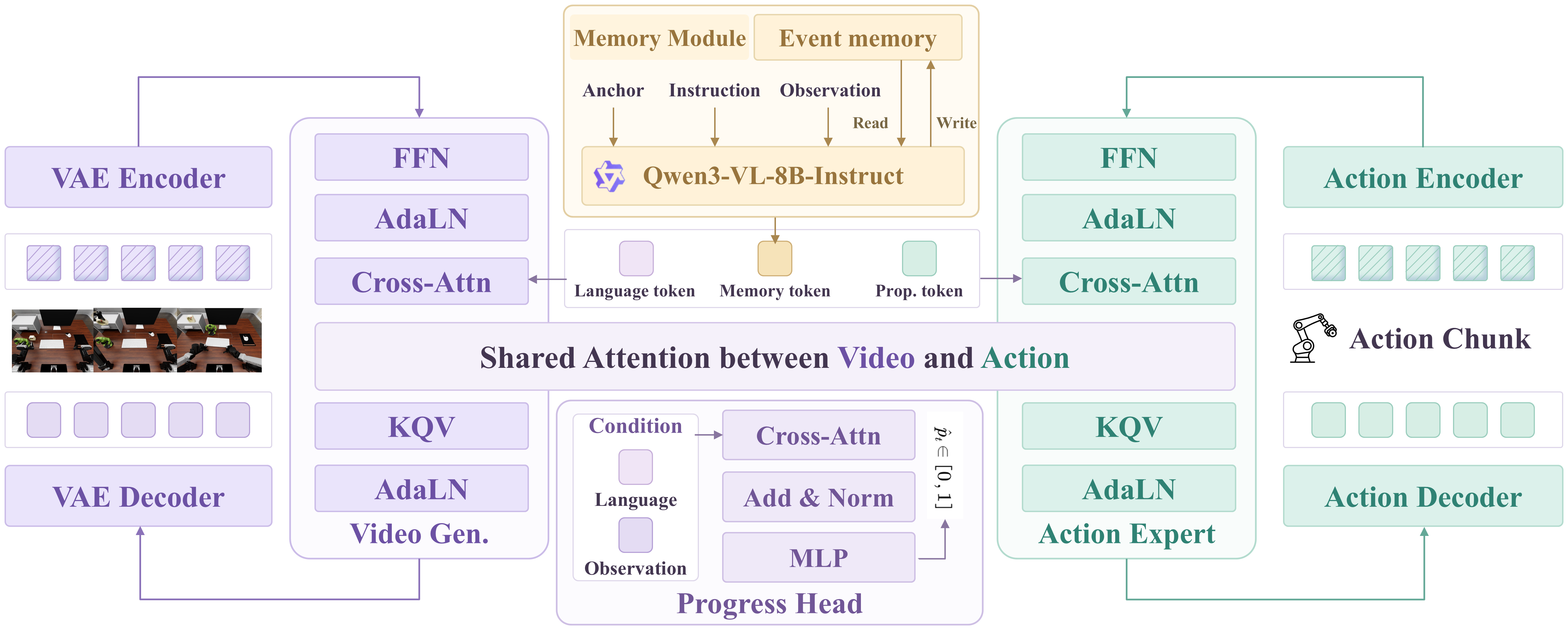}
    \caption{
        \textbf{\method{} Architecture.}
        The VGM and action experts exchange information through
        joint attention to model visual dynamics and actions.
        The memory module supports subtask planning using interaction
        history, while the progress head estimates task progress.
    }
    \label{fig:architecture}
\end{figure}

As illustrated in Figure~\ref{fig:architecture}, the VGM and
action experts interact through masked joint attention in a
shared attention space while retaining modality-specific parameters.
The mask enables bidirectional interaction between future video
and action tokens and prevents clean observation tokens from
attending to noisy prediction tokens.
The resulting features are routed back to their respective experts.
We train both experts using flow matching, with their prediction
heads estimating velocity fields for future video latents and
continuous actions, each conditioned on its corresponding
noise level.

\noindent\textbf{Action Space.}
We map native joint-space or end-effector actions and
proprioceptive states into a shared 80-dimensional representation
$\mathbf{a}_t,\mathbf{s}_t\in\mathbb{R}^{80}$
using source-specific normalization and channel
mappings~\cite{qwen_robotmanip,openwam_alpha}.
Unused dimensions are zero-padded, and a binary mask
$\mathbf{m}_t\in\{0,1\}^{80}$ restricts action supervision
to valid dimensions.
At deployment, the relevant predictions are extracted
and denormalized to the target robot's native action format.

\noindent\textbf{Memory Module.}
We maintain an explicit event memory~\cite{chen2026rmbench}
that pairs subtask descriptions with key observations to support
planning from interaction history.
A planner $P_{\psi}$ based on Qwen3-VL-8B-Instruct~\cite{qwen3vl}
takes the global task instruction $g$, the initial observation
$\mathbf{o}_0$, the event memory $\mathcal{E}_t$, and a recent
observation window $\mathcal{W}_t$ as input and predicts the
current subtask description $c_t$ and selected keyframe indices
$\mathcal{K}_t$:
\begin{equation}
(c_t,\mathcal{K}_t)
=
P_{\psi}\!\left(
g,\mathbf{o}_0,\mathcal{E}_t,\mathcal{W}_t
\right).
\label{eq:memory_planning}
\end{equation}
Selected keyframes are buffered and committed to memory with
the preceding subtask description when the planner switches
subtasks or declares task completion.
The generated subtask $c_t$ serves as the language condition
of the world-action backbone, connecting historical information
with current action generation.

\noindent\textbf{Progress Head.}
We introduce an auxiliary progress head that estimates
demonstration progress from current observations, the task
instruction, and visual history.
A query $\mathbf{q}_t$, constructed from current visual and task
features, retrieves information from the encoded visual history
$\mathbf{H}_t$:
\begin{equation}
\hat{p}_t =
\sigma\!\left(
f_p\!\left(
\operatorname{LN}\!\left[
\mathbf{q}_t +
\operatorname{MHA}(\mathbf{q}_t,\mathbf{H}_t,\mathbf{H}_t)
\right]
\right)
\right),
\label{eq:progress_head}
\end{equation}
where $\operatorname{MHA}$ denotes multi-head cross-attention,
with $\mathbf{q}_t$ as the query and $\mathbf{H}_t$ as both keys
and values. $\operatorname{LN}$ denotes layer normalization,
$f_p$ is a multilayer perceptron, and $\sigma$ is the sigmoid
function. The output $\hat{p}_t\in[0,1]$ represents normalized
demonstration progress.
The neural history representation $\mathbf{H}_t$ is distinct
from the planner's explicit event memory and also conditions
the action branch through a gated residual adapter. We construct progress targets as $y_t=i_t/(T-1)$,
where $i_t\in\{0,\ldots,T-1\}$ is the zero-based index of the
current observation in the unaugmented observation sequence,
and $T$ is the number of frames in that sequence.
We introduce temporal rewind augmentation by locally reversing
the observation sequence while retaining each frame's original
index for target computation.
The reversed segments therefore contain decreasing progress
targets, providing supervision for backward transitions
alongside forward progress.
We minimize the mean squared error between predicted and target
progress over both forward and rewind samples, jointly optimizing
the progress head and the shared neural history representation.
Synthetic rewind samples contribute only to progress supervision.

\noindent\textbf{Training Pipeline.}
We adopt two stages of continual pretraining, followed by
adaptation to downstream benchmarks.
Both pretraining stages combine human egocentric data,
real-world robot data, and synthetic robot data from simulation,
while retaining a proportion of historical data.

\noindent\textbf{\textit{Stage I.}}
We initialize \method~ from the pretrained OpenWAM
checkpoint~\cite{openwam_alpha} and continue pretraining
on approximately 3,055 hours of data, comprising 910 hours
of human egocentric videos and 2,145 hours of robot data.
Approximately 15\% of the corpus duration overlaps with
the original OpenWAM pretraining dataset, while the remainder
introduces additional interaction data.
This stage jointly optimizes video and action modeling,
with human egocentric data providing video supervision only.

\noindent\textbf{\textit{Stage II.}}
Starting from the \textit{Stage I} checkpoint, we continue pretraining
on approximately 3,087 hours of data, including 845 hours
of human egocentric videos and 2,242 hours of  robot data.
We retain the same replay proportion: 15\% of the corpus
duration consists of data reused from \textit{Stage I}.
This stage follows the same video and action training
objectives while incorporating additional interaction data
and maintaining exposure to the preceding data distribution.
The reported stage sizes include replayed data.

\noindent\textbf{\textit{Stage III.}} Starting from the \textit{Stage II} checkpoint,
We fine-tune \method~ on demonstrations from each simulation benchmark,
jointly optimizing VGM, action expert,
and the progress head.
For RoboMemArena~\cite{robomemarena} and the Memory and Long-Horizon categories of RoboDojo~\cite{robodojo},
we incorporate the memory module.

\noindent\textbf{Training Objectives.}
We train the VGM and the action expert using flow matching.
For a clean target $\mathbf{x}_0$, representing either future
video latents or a normalized action chunk, we construct
the noisy input and target velocity as
\begin{equation}
\mathbf{x}_{\tau}
=
(1-\tau)\mathbf{x}_0+\tau\boldsymbol{\epsilon},
\qquad
\mathbf{v}^{*}
=
\boldsymbol{\epsilon}-\mathbf{x}_0,
\label{eq:flow_matching_path}
\end{equation}
where $\boldsymbol{\epsilon}\sim\mathcal{N}(\mathbf{0},\mathbf{I})$
and $\tau\in[0,1]$.
Noise levels are sampled independently for each video example
and its associated action chunk using their respective shifted
schedules.
The observed first video latent frame remains clean and is
excluded from the video prediction loss.

For training samples $\xi$ drawn from a distribution
$\mathcal{D}$, the combined flow matching objective is
\begin{equation}
\mathcal{L}_{\mathrm{FM}}(\mathcal{D})
=
\mathbb{E}_{\xi\sim\mathcal{D}}\!\left[
\lambda_v\mathcal{L}_{\mathrm{video}}(\xi)
+
\lambda_a I_{\mathrm{act}}(\xi)
\mathcal{L}_{\mathrm{act}}(\xi)
\right],
\label{eq:flow_matching_objective}
\end{equation}
where $\lambda_v$ and $\lambda_a$ weight the video and action
objectives, respectively, and $I_{\mathrm{act}}(\xi)$ equals
one when the sample contains valid action supervision and
zero otherwise.
Both losses are squared velocity prediction errors,
weighted by their noise schedules and averaged over valid
target elements.
Masks exclude temporal padding, clean conditioning video
latents, and unavailable action dimensions.
Human egocentric samples therefore contribute only to
the video objective.

\textit{Stages I} and \textit{II} use
their respective mixed training distributions, while \textit{Stage III}
uses the target benchmark distribution.
Let $\mathcal{D}_s$ denote the training distribution of stage $s$.
All three stages optimize the joint objective:
\begin{equation}
\mathcal{L}^{(s)}
=
\mathcal{L}_{\mathrm{FM}}(\mathcal{D}_s)
+
\lambda_p\mathcal{L}_{\mathrm{prog}}^{(s)},
\label{eq:finetuning_objective}
\end{equation}
where $\lambda_p=0.5$ and $\mathcal{L}_{\mathrm{prog}}^{(s)}$
is the mean squared progress regression loss over forward
and rewind samples in stage $s$.
This auxiliary loss jointly updates the progress head
and shared neural history representation.
Synthetic rewind samples contribute only to
$\mathcal{L}_{\mathrm{prog}}^{(s)}$.

\section{Experiments}
We design our experiments to evaluate whether \method{}
improves robotic manipulation performance.
In particular, we focus on the following questions:
\begin{tcolorbox}[
    enhanced, frame hidden, sharp corners,
    colback=AILAbstractBackground,
    borderline west={2pt}{0pt}{AILAccentColor},
    boxsep=0pt,
    left=9pt, right=9pt, top=6pt, bottom=6pt,
    before skip=7pt, after skip=10pt
]
    \small\ailheadingfont
    \renewcommand{\arraystretch}{1.22}

    \begin{tabularx}{\linewidth}{
        @{}
        >{\color{AILAccentColor}}l
        @{\hspace{7pt}}
        >{\raggedright\arraybackslash}X
        @{}
    }
        Q1: & How does \method{} compare with existing VLAs and
        WAMs on standard manipulation benchmarks? \\

        Q2: & How does continual pretraining affect the
        manipulation performance of \method{}? \\

        Q3: & How does the memory module affect performance
        on manipulation tasks? \\

        Q4: & How does the progress head affect task progress
        estimation and manipulation performance? \\

        Q5: & Can \method{} be effectively deployed on
        real-world robotic tasks?
    \end{tabularx}
\end{tcolorbox}
\subsection{Simulation Experimental Setup}
\noindent\textbf{Benchmark Selection.}
We evaluate \method{} on four benchmarks:
LIBERO~\cite{libero}, LIBERO-PLUS~\cite{libero-plus},
RoboDojo~\cite{robodojo}, and RoboMemArena~\cite{robomemarena}.
LIBERO~\cite{libero} evaluates language-conditioned manipulation across four
task suites: Spatial, Object, Goal, and Long.
LIBERO-PLUS~\cite{libero-plus} evaluates policy robustness
across seven perturbation types, such as camera and lighting
variations.
RoboDojo~\cite{robodojo} evaluates generalization under standard and randomized
settings, precision manipulation, long-horizon execution, memory,
and open-vocabulary instruction following.
RoboMemArena~\cite{robomemarena} evaluates memory-dependent manipulation across four
categories: Transferring, Occlusion, Counting, and Sequence.

\noindent\textbf{Evaluation Metrics.}
We use \textbf{S}uccess \textbf{R}ate~(\textbf{SR}) as the evaluation
metric on LIBERO~\cite{libero} and LIBERO-PLUS~\cite{libero-plus}. We evaluate 50 rollouts per task on LIBERO and LIBERO-PLUS. On RoboDojo~\cite{robodojo}, we report \textbf{SR} and the average score
(\textbf{Score}), which measure full task completion and partial
task progress, respectively. On RoboMemArena~\cite{robomemarena}, we use
\textbf{T}ask \textbf{S}uccess \textbf{R}ate~(\textbf{TSR}) and
\textbf{C}umulative \textbf{S}uccess \textbf{R}ate~(\textbf{CSR}).
\textbf{TSR} measures full-task completion, whereas \textbf{CSR} measures the average
fraction of completed stages to reflect partial task progress.

\noindent\textbf{Algorithmic Baselines.}
We compare \method{} with $\pi_{0.5}$~\cite{pi05},
StarVLA-$\alpha$~\cite{starvla_alpha}, Fast-WAM~\cite{fastwam},
4D-WAM~\cite{four_d_wam}, and OpenWAM-$\alpha$~\cite{openwam_alpha}.
The LIBERO and LIBERO-PLUS comparisons also include ABot-M0~\cite{abot_m0},
HoloBrain-0-GD~\cite{holobrain0}, and Cosmos Policy~\cite{kim2026cosmos}.
The RoboDojo comparisons include Spatial Forcing~\cite{spatial_forcing},
Hy-Embodied-0.5-VLA~\cite{hy_embodied_05_vla}, Xiaomi-Robotics-1~\cite{xiaomi_robotics_1},
Galaxea G0.5~\cite{galaxea_g05}, GigaWorld-Policy~\cite{gigaworld_policy},
and X-WAM~\cite{xwam}. On RoboMemArena, we also compare with
HiF-VLA~\cite{hif-vla}, MemoryVLA~\cite{memoryvla}, and PrediMem~\cite{robomemarena}.

\subsection{Results Analysis}
\begin{table}[!htbp]
    \centering
    \caption{
        Comparison on the RoboDojo benchmark.
        We report per-category \textbf{SR}~(\%) and \textbf{Score},
        along with their overall averages.
    }
    \label{tab:robodojo}
    \fontsize{8.5}{11}\selectfont
    \setlength{\tabcolsep}{1.4pt}
    \renewcommand{\arraystretch}{1.24}

    \begin{tabularx}{\linewidth}{l*{14}{Y}}
        \toprule

        \multirow{2}{*}{\textbf{Method}}
        & \multicolumn{2}{@{}c@{}}{\footnotesize\ailheadingfont Gen-Std}
        & \multicolumn{2}{@{}c@{}}{\footnotesize\ailheadingfont Gen-Rand}
        & \multicolumn{2}{@{}c@{}}{\footnotesize\ailheadingfont Precision}
        & \multicolumn{2}{@{}c@{}}{\footnotesize\ailheadingfont Long-Horizon}
        & \multicolumn{2}{@{}c@{}}{\footnotesize\ailheadingfont Memory}
        & \multicolumn{2}{@{}c@{}}{\footnotesize\ailheadingfont Open}
        & \multicolumn{2}{@{}c@{}}{\footnotesize\ailheadingfont Average} \\

        \cmidrule(lr){2-3}
        \cmidrule(lr){4-5}
        \cmidrule(lr){6-7}
        \cmidrule(lr){8-9}
        \cmidrule(lr){10-11}
        \cmidrule(lr){12-13}
        \cmidrule(lr){14-15}

        & \textbf{SR} & \textbf{Score}
        & \textbf{SR} & \textbf{Score}
        & \textbf{SR} & \textbf{Score}
        & \textbf{SR} & \textbf{Score}
        & \textbf{SR} & \textbf{Score}
        & \textbf{SR} & \textbf{Score}
        & \textbf{SR} & \textbf{Score} \\
        \midrule

        \rowcolor{black!5}
        \multicolumn{15}{l}{\textbf{Vision-Language-Action Models}} \\
        \midrule

        StarVLA-$\alpha$
        & 5.00  & 7.54
        & 0.00  & 0.33
        & 4.33  & 9.90
        & 6.50  & 14.15
        & 2.44  & 3.34
        & 0.58  & 0.68
        & 3.24  & 6.40 \\

        $\pi_{0.5}$
        & 15.00 & 20.93
        & 1.00  & 5.82
        & 5.50  & 12.40
        & 14.67 & 23.54
        & 4.56  & 5.78
        & 0.67  & 1.98
        & 6.91  & 11.41 \\

        Spatial Forcing
        & 15.00 & 21.25
        & 4.00  & 6.98
        & 10.58 & 17.33
        & 14.58 & 23.26
        & 4.11  & 5.43
        & 1.58  & 1.78
        & 8.04  & 12.38 \\

        Hy-Embodied-0.5-VLA
        & 17.00 & 21.98
        & 0.00  & 1.57
        & 8.00  & 13.81
        & 14.92 & 25.74
        & 12.11 & 13.37
        & 0.58  & 0.65
        & 8.80  & 13.07 \\

        Xiaomi-Robotics-1
        & \textbf{28.00} & \textbf{35.65}
        & 6.00  & 11.44
        & 18.83 & 26.69
        & 23.67 & 38.39
        & 6.56  & 7.81
        & 3.58  & 3.94
        & 13.93 & 20.07 \\

        Galaxea G0.5
        & 20.00 & 26.74
        & 6.00  & 11.16
        & \textbf{20.42} & \textbf{28.25}
        & \textbf{32.25} & \textbf{44.12}
        & 7.33  & 8.61
        & 1.58  & 1.73
        & 14.88 & 20.23 \\

        \midrule
        \rowcolor{black!5}
        \multicolumn{15}{l}{\textbf{World Action Models}} \\
        \midrule

        Fast-WAM
        & 2.00 & 4.33
        & 0.00 & 0.34
        & 0.00 & 1.96
        & 5.17 & 9.14
        & 3.44 & 3.55
        & 0.42 & 0.42
        & 2.03 & 3.48 \\

        GigaWorld-Policy
        & 6.00 & 10.28
        & 0.00 & 0.41
        & 1.83 & 6.15
        & 8.92 & 15.51
        & 2.22 & 3.46
        & 0.50 & 0.54
        & 3.27 & 6.20 \\

        X-WAM
        & 5.00 & 11.24
        & 1.00 & 3.54
        & 1.83 & 6.72
        & 9.08 & 17.47
        & 4.67 & 6.32
        & 0.25 & 0.57
        & 3.83 & 7.69 \\

        OpenWAM-$\alpha$
        & 25.56 & 33.16
        & 4.11  & 8.26
        & 9.25  & 18.45
        & 25.33 & 34.93
        & 10.56 & 11.17
        & 1.08  & 1.41
        & 11.92 & 17.18 \\

        \midrule
        \rowcolor{AILAccentColor!9}
        \textbf{\method{} \textit{(Stage~I)}}
        & 22.44 & 30.95
        & 4.89  & 9.80
        & 10.33 & 17.15
        & 28.08 & 39.72
        & 14.56 & 15.26
        & \textbf{3.92} & \textbf{4.85}
        & 14.11 & 19.47 \\

        \rowcolor{AILAccentColor!9}
        \textbf{\method{} \textit{(Stage~II)}}
        & 27.44 & 35.31
        & \textbf{7.44} & \textbf{12.69}
        & 17.25 & 24.48
        & 28.50 & 40.15
        & \textbf{14.78} & \textbf{15.42}
        & 3.25 & 3.57
        & \textbf{16.24} & \textbf{21.52} \\

        \bottomrule
    \end{tabularx}
\end{table}

\noindent\textbf{Key Finding 1: Continual pretraining improves downstream benchmark performance and generalization.}
As shown in Tables~\ref{tab:libero_plus} and~\ref{tab:robodojo},
compared with OpenWAM-$\alpha$, \method{} \textit{Stage~I}
improves the average \textbf{SR} on LIBERO-PLUS by 8.7\%,
with \textit{Stage~II} providing a further gain of 4.7\%.
On RoboDojo, \textit{Stage~I} improves the average
\textbf{SR} / \textbf{Score} by 2.19\% / 2.29, followed
by further gains of 2.13\% / 2.05 at \textit{Stage~II}.
In contrast, the \textbf{SR} on LIBERO is already near
saturation and increases by only 0.3\% from \textit{Stage~I}
to \textit{Stage~II}. These results suggest that, as \method{}
learns from more pretraining data and interaction experience,
it maintains strong basic manipulation performance while
improving its ability to handle environmental perturbations
and complex manipulation tasks.

\begin{table}[!htbp]
    \centering
    \caption{
        Comparison on the RoboMemArena benchmark.
        We report per-category \textbf{TSR} \& \textbf{CSR} (\%), along with their overall averages.
    }
    \label{tab:robomemarena}

    \small
    \setlength{\tabcolsep}{4pt}
    \renewcommand{\arraystretch}{1.12}
    \begin{tabularx}{\linewidth}{l*{10}{>{\centering\arraybackslash}X}}
        \toprule

        \multirow{2}{*}{\textbf{Method}}
        & \multicolumn{2}{c}{\textbf{Transferring}}
        & \multicolumn{2}{c}{\textbf{Occlusion}}
        & \multicolumn{2}{c}{\textbf{Counting}}
        & \multicolumn{2}{c}{\textbf{Sequence}}
        & \multicolumn{2}{c}{\textbf{Average}} \\

        \cmidrule(lr){2-3}
        \cmidrule(lr){4-5}
        \cmidrule(lr){6-7}
        \cmidrule(lr){8-9}
        \cmidrule(lr){10-11}

        & \textbf{TSR} & \textbf{CSR}
        & \textbf{TSR} & \textbf{CSR}
        & \textbf{TSR} & \textbf{CSR}
        & \textbf{TSR} & \textbf{CSR}
        & \textbf{TSR} & \textbf{CSR} \\
        \midrule

        $\pi_{0.5}$
        & 20.0 & 42.8
        & 12.7 & 17.2
        & 14.3 & 50.9
        & 60.0 & 71.6
        & 21.5 & 38.7 \\

        HiF-VLA
        & 17.5 & 38.9
        & 12.7 & 27.1
        & 8.6 & 45.9
        & 42.5 & 70.2
        & 16.9 & 39.8 \\

        MemoryVLA
        & 15.0 & 37.2
        & 7.3 & 13.1
        & 14.3 & 55.1
        & 37.5 & 65.2
        & 15.0 & 35.3 \\

        PrediMem
        & 22.5 & \textbf{45.2}
        & 27.3 & 38.4
        & 45.7 & 69.3
        & 72.5 & \textbf{89.5}
        & 38.5 & 55.2 \\

        \midrule

        w/o Memory Module
        & 20.6 & 33.1
        & 20.2 & 35.2
        & 30.7 & 54.3
        & 64.4 & 80.0
        & 29.9 & 46.9 \\

        \rowcolor{AILAccentColor!9}
        \textbf{\method~(Ours)}
        & \textbf{25.6} & 41.9
        & \textbf{52.0} & \textbf{68.6}
        & \textbf{50.7} & \textbf{71.8}
        & \textbf{77.5} & 88.1
        & \textbf{51.5} & \textbf{68.4} \\

        \bottomrule
    \end{tabularx}
\end{table}

\noindent\textbf{Key Finding 2: The memory module improves performance on long-horizon and memory tasks.}
On RoboMemArena (Table~\ref{tab:robomemarena}), \method{}
achieves average \textbf{TSR} and \textbf{CSR} of 51.5\%
and 68.4\%, respectively, with absolute gains of 21.6\%
and 21.5\% over the variant without the memory module.
On RoboDojo, the largest gains are observed in
\textit{Long-Horizon} and \textit{Memory}.
Across the three evaluated tasks in these categories
(Table~\ref{tab:ablation_m1}), average \textbf{SR} /
\textbf{Score} improve by 7.7\% / 10.7.
These gains are consistent with complementary benefits
from continual pretraining and the memory module:
additional pretraining expands the model's interaction
experience, while memory associates previous subtasks
with visual keyframes to retain earlier observations
and completed interactions, supporting subsequent
planning in long-horizon and memory-dependent tasks.

\noindent\textbf{Agent evaluation on RoboDojo.}
Across four RoboDojo tasks, \texttt{gpt6.2-Astra-Max} achieved its
highest average success rate (76.25\%) when paired with \method{}
(Table~\ref{tab:robodojo_agent}).
All three policies achieved at least 90\% success on \emph{Stack Bowls}
and \emph{Classify Objects}, whereas even the best policy completed
only 25\% of trials on \emph{Pack Objects into Box}.
OpenWAM-$\alpha$ performed best on \emph{Fold Clothes} (90\%),
suggesting that the choice of manipulation policy depends on the task,
even with a common agent.
During evaluation, waiting for API responses prolonged task execution,
and repeated calls incurred substantial costs. These observations
highlight the value of reporting end-to-end execution time and API cost
per successful episode alongside success rate.

\begin{table}[htbp]
    \centering
    \caption{\textbf{Agent evaluation on four selected RoboDojo tasks.}
    Each policy is paired with \texttt{gpt6.2-Astra-Max}.}
    \label{tab:robodojo_agent}

    \small
    \renewcommand{\arraystretch}{1.3}

    \begin{tabular*}{\linewidth}{@{\extracolsep{\fill}}lccc@{}}
        \hline
        Task
            & $\pi_{0.5}$~\cite{pi05}
            & OpenWAM-$\alpha$~\cite{openwam_alpha}
            & \method{} \\
        \hline
        Stack Bowls
            & 90\% (18/20) & \textbf{100\%} (20/20) & \textbf{100\%} (20/20) \\
        Classify Objects
            & \textbf{100\%} (20/20) & 95\% (19/20) & \textbf{100\%} (20/20) \\
        Pack Objects into Box
            & 15\% (3/20) & 10\% (2/20) & \textbf{25\%} (5/20) \\
        Fold Clothes
            & 55\% (11/20) & \textbf{90\%} (18/20) & 80\% (16/20) \\
        \hline
        Average
            & 65\% (52/80) & 73.75\% (59/80) & \textbf{76.25\%} (61/80) \\
        \hline
    \end{tabular*}
\end{table}

\subsection{Real-World Experimental Setup}
\begin{figure}[!htbp]
    \centering
    \includegraphics[width=.76\linewidth,height=.28\textheight,keepaspectratio]{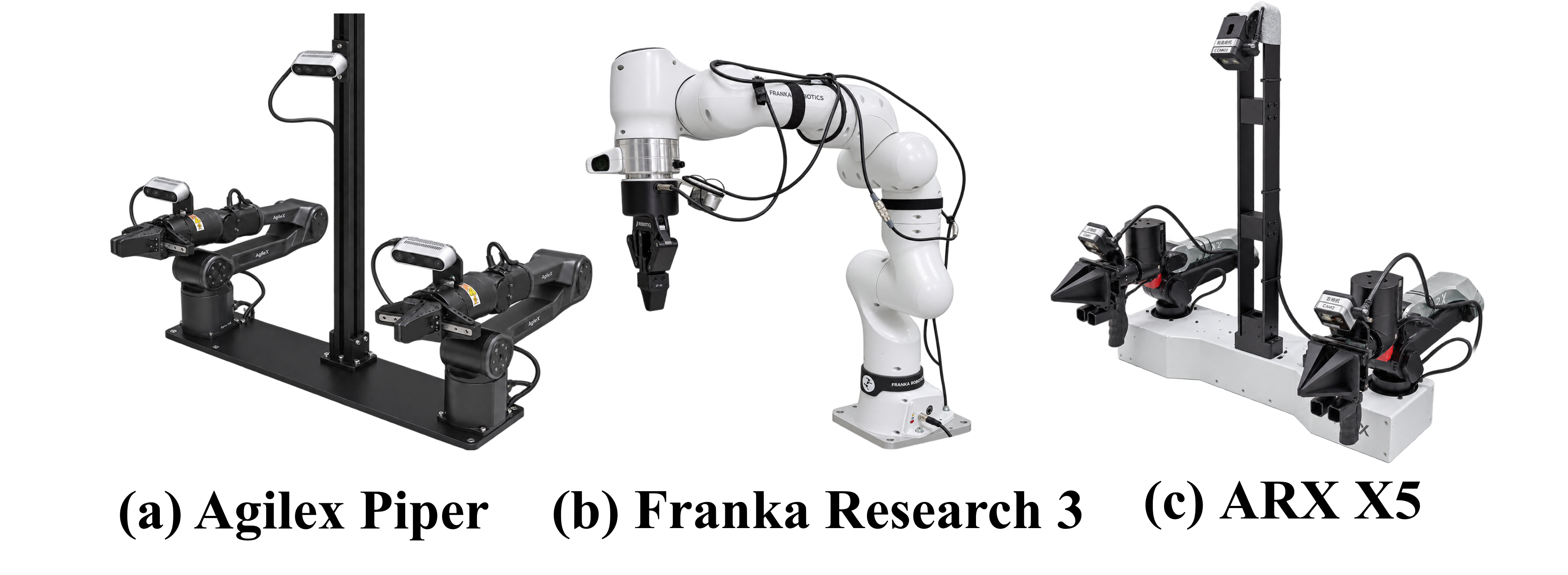}
    \caption{
        \textbf{Real-world robotic platforms.}
        (a) dual-arm AgileX Piper
        (b) single-arm Franka Research 3
        (c) dual-arm ARX X5.
    }
    \label{fig:hardware_platform}
\end{figure}

\noindent\textbf{Hardware Platform.}
We conduct real-world experiments on three robotic platforms: a dual-arm AgileX Piper, a Franka Research 3 (FR3), and a dual-arm ARX X5, as shown in Figure~\ref{fig:hardware_platform}. The AgileX Piper and FR3 are equipped with Intel RealSense
D435i RGB cameras, while the ARX X5 uses Intel RealSense
D405 RGB cameras.

\noindent\textbf{Evaluation Settings.}
We evaluate each task under \textbf{I}n-\textbf{D}istribution  \textbf{(ID)} and
\textbf{O}ut-\textbf{O}f-\textbf{D}istribution \textbf{(OOD)} settings.
In the \textbf{ID} setting, scene configurations are clean and consistent
with the training distribution.
In the \textbf{OOD} setting, we introduce variations in object positions,
distractors, target layouts and heights, lighting, and instruction
phrasing. We report \textbf{SR} for each robot under both evaluation settings.

\noindent\textbf{Training Details.}
Each task consists of 200 demonstrations. The model undergoes Supervised Fine-Tuning (SFT) on the real-world datasets for 2 epochs. During evaluation, we conduct 20 trials for each task. Specifically, under the \textbf{OOD} setting, the environmental conditions of these 20 trials are randomly distributed across the five perturbation types to rigorously assess robustness.

\begin{figure}[!htbp]
    \centering
    \includegraphics[
        width=\linewidth,
        height=0.80\textheight,
        keepaspectratio
    ]{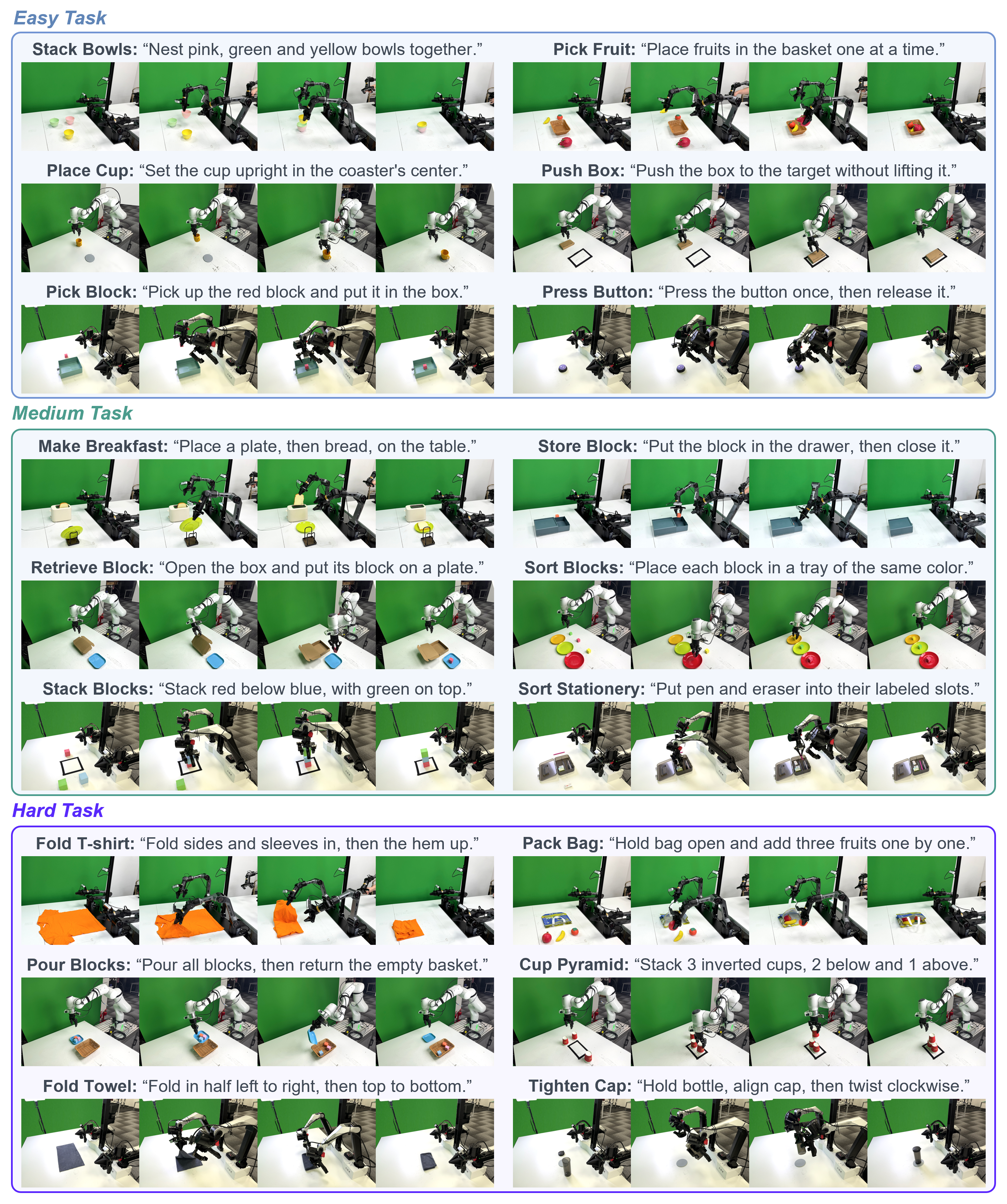}
    \caption{%
        \textbf{Visualization of the 18 real-world tasks.}
        Within each difficulty level, each row shows two tasks
        performed by the same robot arm.
        Easy tasks: \emph{Stack Bowls, Pick Fruit, Place Cup, Push Box,
        Pick Block, Press Button}.
        Medium tasks: \emph{Make Breakfast, Store Block, Retrieve Block,
        Sort Blocks, Stack Blocks, Sort Stationery}.
        Hard tasks: \emph{Fold T-shirt, Pack Bag, Pour Blocks,
        Cup Pyramid, Fold Towel, Tighten Cap}.%
    }
    \label{fig:real_robot_tasks}
\end{figure}

\noindent\textbf{Task Settings.}
We evaluate \method{} on 18 real-world manipulation tasks across
three robotic platforms, as shown in Figure ~\ref{fig:real_robot_tasks}.
The tasks are divided into three difficulty levels:
\textit{Easy}, \textit{Medium}, and \textit{Hard}.
Task difficulty is determined by the number of manipulation
steps and the complexity of object interactions.
Each difficulty level contains six tasks, with two tasks per robot. Detailed task descriptions are provided in the supplementary material.

\begin{table}[!htbp]
    \centering
    \caption{Comparison on the Real-World task. We report \textbf{SR} (\%).}
    \label{tab:realworld}
    \footnotesize
    \setlength{\tabcolsep}{2pt}
    \renewcommand{\arraystretch}{1.12}

    \begin{tabularx}{\linewidth}{l*{8}{Y}}
        \toprule
        \multirow{2}{*}{Method}
        & \multicolumn{2}{c}{Easy}
        & \multicolumn{2}{c}{Medium}
        & \multicolumn{2}{c}{Hard}
        & \multicolumn{2}{c}{Average} \\
        \cmidrule(lr){2-3}
        \cmidrule(lr){4-5}
        \cmidrule(lr){6-7}
        \cmidrule(l){8-9}
        & ID & OOD & ID & OOD & ID & OOD & ID & OOD \\
        \midrule

        $\pi_{0.5}$
        & \textbf{87.5} & 73.3
        & 55.8 & 34.2
        & 38.3 & 15.8
        & 60.6 & 41.1 \\

        OpenWAM-$\alpha$
        & 80.8 & 75.8
        & 65.0 & 49.2
        & 40.8 & 17.5
        & 62.2 & 47.5 \\

        \midrule
        \rowcolor{AILAccentColor!9}
        \textbf{\method{} (Ours)}
        & 85.0 & \textbf{78.3}
        & \textbf{69.2} & \textbf{59.2}
        & \textbf{46.7} & \textbf{21.7}
        & \textbf{66.9} & \textbf{53.1} \\

        \bottomrule
    \end{tabularx}
\end{table}
\noindent\textbf{Key Finding 3: \method{} improves real-world manipulation under distribution shifts.}
As shown in Table~\ref{tab:realworld}, \method{} achieves the highest average \textbf{SR} of 66.9\% in the \textbf{ID} setting and 53.1\% in the \textbf{OOD} setting, with absolute \textbf{SR} gains of 4.7\% and 5.6\% over OpenWAM-$\alpha$, respectively.
The largest improvement occurs on \textit{Medium} tasks in the \textbf{OOD} setting, where \textbf{SR} reaches 59.2\%, compared with 49.2\% for OpenWAM-$\alpha$ and 34.2\% for $\pi_{0.5}$.
Within this difficulty level, the absolute performance drop from the \textbf{ID} setting to the \textbf{OOD} setting decreases from 15.8\% for OpenWAM-$\alpha$ to 10.0\% for \method{}, indicating better retention of manipulation capability under distribution shifts.
Together with the highest \textbf{SR} across all three difficulty levels in the \textbf{OOD} setting, these results support the transferability of the learned representations, consistent with our goal of expanding interaction coverage through continual pretraining.
Nevertheless, the gains do not imply uniform robustness: $\pi_{0.5}$ retains the best performance on \textit{Easy} tasks in the \textbf{ID} setting, while \method{} achieves only 21.7\% on \textit{Hard} tasks in the \textbf{OOD} setting, despite outperforming both baselines.
The latter highlights a remaining challenge in maintaining reliable manipulation when increased task difficulty coincides with distribution shifts.

\subsection{Ablation Study}
\noindent\textbf{Memory Module.}
Table~\ref{tab:ablation_m1} examines the contributions of
event memory and the anchor on three tasks.
The full model achieves the highest average
\textbf{SR} / \textbf{Score} of
\textbf{25.3\%} / \textbf{33.7}, compared with
\textbf{17.6\%} / \textbf{23.0} without the memory module.
Removing event memory produces a larger average degradation
than removing the anchor, suggesting that retaining
task-level execution history is particularly important
for subtask planning.
Event records associate completed subtasks with visual
keyframes, providing information about prior interactions
that may not be recoverable from the current observation.
This information helps distinguish visually similar states
that require different subsequent actions.
The anchor provides a complementary reference for
interpreting changes relative to the initial scene.
Its smaller average contribution may reflect overlapping
information available in other historical observations
and event keyframes.
The benefits are also task dependent:
on \textit{Fill Pen Holder}, the full model improves
\textbf{SR} / \textbf{Score} from
\textbf{6.0\%} / \textbf{15.4} without memory to
\textbf{21.3\%} / \textbf{41.2}, whereas removing the
anchor slightly improves \textit{Make Kong}.
Together, these results suggest that the usefulness of
each memory component depends on the historical information
required for the task.

\begin{table}[!htbp]
    \centering
    \caption{
        Ablation studies on the RoboDojo benchmark.
    }
    \label{tab:ablation_m1}
    \footnotesize
    \setlength{\tabcolsep}{2pt}
    \renewcommand{\arraystretch}{1.12}

    \begin{tabularx}{\linewidth}{l*{4}{Y}}
        \toprule
        Method
        & Fill Pen Holder & Make Kong & Cover Blocks
        & Average \\
        \midrule
        w/o Memory Module
        & 6.0\% / 15.4
        & 30.0\% / 31.3
        & 16.7\% / 22.3
        & 17.6\% / 23.0 \\

        w/o Event
        & 5.3\% / 14.6
        & 32.0\% / 32.7
        & 18.0\% / 22.9
        & 18.4\% / 23.4 \\

        w/o Anchor
        & 17.3\% / 29.5
        & \textbf{34.7\%} / \textbf{35.1}
        & 20.7\% / 24.9
        & 24.2\% / 29.8 \\

        \rowcolor{AILAccentColor!9}
        \textbf{\method~(Ours)}
        & \textbf{21.3\%} / \textbf{41.2}
        & 33.3\% / 33.3
        & \textbf{21.3\%} / \textbf{26.5}
        & \textbf{25.3\%} / \textbf{33.7} \\
        \bottomrule
    \end{tabularx}

    \vspace{1pt}
    \begin{minipage}{\columnwidth}
        \raggedright
        \footnotesize
        \textbf{\textit{Note:}} Fill Pen Holder \& Make Kong
        are from the Long-Horizon category, and Cover Blocks
        is from the Memory category. We report \textbf{SR} /
        \textbf{Score}.
    \end{minipage}
\end{table}

\noindent\textbf{Progress Head.}
Table~\ref{tab:ablation_progress} shows that the progress
head improves average \textbf{SR} from 73.1\% to 76.2\%.
Without temporal rewind augmentation, \textbf{SR} drops
to 66.9\%, below the variant without the progress head,
suggesting that the benefit depends on the supervision design.
Forward-only demonstrations correlate progress with temporal
order, potentially encouraging a temporal shortcut.
Rewind introduces backward transitions with decreasing
progress targets, discouraging reliance on monotonic
temporal cues and providing more informative progress supervision.
\begin{table}[!htbp]
    \centering
    \caption{
        Ablation of the progress head and temporal rewind
        augmentation on three LIBERO-PLUS tasks.
        We report \textbf{SR} (\%).
    }
    \label{tab:ablation_progress}
    \footnotesize
    \setlength{\tabcolsep}{3pt}
    \renewcommand{\arraystretch}{1.12}

    \begin{tabularx}{\linewidth}{l*{4}{>{\centering\arraybackslash}X}}
        \toprule
        Method
        & Task 1
        & Task 2
        & Task 3
        & Average \\
        \midrule

        w/o Progress Head
        & 98.2 & 74.0 & 47.1 & 73.1 \\

        w/o Rewind Aug.
        & 92.5 & 70.4 & 37.8 & 66.9 \\

        \rowcolor{AILAccentColor!9}
        \textbf{\method{} (Ours)}
        & \textbf{98.9}
        & \textbf{80.3}
        & \textbf{49.3}
        & \textbf{76.2} \\

        \bottomrule
    \end{tabularx}

    \vspace{1pt}
    \parbox{\columnwidth}{\footnotesize
        \textbf{\textit{Note.}}
        \textbf{Task 1:} Turn on the stove and put the
        moka pot on it.
        \textbf{Task 2:} Put the black bowl in the bottom
        drawer of the cabinet and close it.
        \textbf{Task 3:} Put the yellow and white mug in
        the microwave and close it.
         Three tasks cover all perturbation categories.
    }
\end{table}

\section{Conclusion}
\label{sec:conclusion}
We presented \method{}, a World-Action Model developed through
continual pretraining on human egocentric and robot data.
The framework combines Atom-Cur for multimodal data curation,
historical replay for successive updates, event memory for
history-aware planning, and auxiliary progress supervision.
Experiments demonstrate strong manipulation performance across
simulation and real-world tasks, suggesting that continual
pretraining is a promising approach for improving robotic
manipulation. Robust execution under distribution shifts and
knowledge retention across longer update sequences remain
important directions for future work.

\begingroup
\small
\setlength{\bibsep}{4pt}
\bibliographystyle{atomwam-references}
\bibliography{reference}
\endgroup
\end{document}